\documentclass[11pt]{article}

\usepackage{arxiv}
\usepackage[utf8]{inputenc}
\usepackage[T1]{fontenc}
\usepackage[hyphens]{url}
\usepackage{graphicx}
\usepackage{natbib}
\usepackage{caption}
\usepackage{hyperref}
\usepackage{booktabs}
\usepackage{amsmath}
\usepackage{amssymb}
\usepackage{placeins}
\usepackage{flafter}

\hypersetup{
  colorlinks=true,
  linkcolor=blue,
  citecolor=blue,
  urlcolor=blue,
  pdftitle={ResRound: Improving Native NVFP4 Training via Sparse Activation Residuals and Activation-Aware Weight Rounding},
  pdfauthor={LuHan Zhang, Xinrui Yang, and Shaohuai Shi}
}

\newcommand{\sar}{SAR}
\newcommand{\awr}{AWR}
\newcommand{\awronly}{AWR-only}
\newcommand{\te}{TE-NVFP4}
\newcommand{\quartet}{Quartet-II}
\newcommand{\tjet}{TetraJet-v2}
\newcommand{\method}{ResRound}
\title{\method: Improving Native NVFP4 Training via Sparse Activation Residuals and Activation-Aware Weight Rounding}
\author{
  \href{https://openreview.net/profile?id=~LuHan_Zhang1}{LuHan Zhang}
  \quad
  \href{https://openreview.net/profile?id=~Xinrui_Yang5}{Xinrui Yang}
  \quad
  \href{https://openreview.net/profile?id=~Shaohuai_Shi1}{Shaohuai Shi}\thanks{Corresponding author.}\\
  \textit{School of Computer Science and Technology, Harbin Institute of Technology, Shenzhen}\\[2pt]
  \textbf{Code: }\href{https://github.com/lhn-zhng/ResRound}{\texttt{github.com/lhn-zhng/ResRound}}
}
\date{}
\renewcommand{\shorttitle}{ResRound}

\begin{document}

\maketitle

\begin{abstract}
Emerging 4-bit GEMM formats such as NVFP4 and MXFP4 provide markedly higher throughput with native hardware support, spurring efforts to close the gap between FP4 and BF16 training using methods like random Hadamard transforms and stochastic rounding. However, current approaches still show an accuracy deficit relative to BF16 when trained with the same token budget. In this paper, through controlled operand-level ablations, we analyze the source of this deficit and identify forward activation and weight quantization as key conditional contributors. In response, we introduce \method{}, which reduces quantization error to obtain better convergence than NVFP4 while maintaining NVFP4-level throughput via three new techniques. 
First, we leverage sparse activation residuals (SAR) by selecting large mean-centered activation outliers using a two-sided threshold and restoring them as a sparse BF16 residual, thereby reducing forward-pass computation error. Second, we propose activation-aware weight rounding (AWR), which uses sampled quantized activations to adjust specific E2M1 up/down rounding choices while keeping the native NVFP4 scaling factors unchanged. Third, we design a fused kernel that integrates residual selection, activation quantization, sparse BF16 correction, and NVFP4 GEMM into a single operation, minimizing the extra compute cost of SAR and AWR without altering the backward pass graph. 
On eight NVIDIA Blackwell GPUs, \method{} achieves \(1.33\times\)/\(1.30\times\) the BF16 training throughput on Llama 2 7B/Llama 3.1 8B, while preserving 96.6\%/96.3\% of the throughput of the state-of-the-art NVFP4 implementation in Transformer Engine (TE-NVFP4). For GPT-2 345M and Llama 1.24B, \method{} recovers 30.7\% and 40.0\% of the final-5\% mean validation-loss gap between TE-NVFP4 and BF16, respectively.

\end{abstract}

\section{Introduction}

Pretraining modern large language models (LLMs) is dominated by dense matrix multiplications (GEMMs) in attention and MLP blocks. Reducing GEMM precision is therefore a direct path to lower training costs, as established by the success of mixed-precision training with FP16 tensor cores~\cite{micikevicius2018mixed}. To further achieve higher throughput, hardware and algorithms have progressed from FP16/BF16 and FP8 to microscaled 4-bit formats such as MXFP4 and NVFP4~\cite{micikevicius2022fp8,tseng2025mxfp4}. In particular, modern GPUs like NVIDIA Blackwell/Rubin GPUs and AMD Instinct GPUs natively support FP4 (NVFP4 or MXFP4): an E2M1 format with fine-grained scaling for activation, weight, and gradient GEMMs~\cite{quartetii2026,tetrajetv2}. This support makes native 4-bit training an attractive systems opportunity, if its training loss can be aligned with the BF16 counterpart.

However, training accurately with NVFP4 remains challenging.
Existing recipes commonly use random Hadamard transforms (RHTs) to redistribute outliers and stochastic rounding (SR) to reduce systematic bias in low-precision gradients~\cite{quartetii2026,tetrajetv2}.
These techniques improve long-horizon training stability but do not eliminate the convergence gap between NVFP4 and BF16.
In particular, even when backward gradients are quantized without systematic bias, forward quantization with a limited codebook and shared scaling factors still perturbs layer outputs, and the resulting errors may accumulate during training.

To pinpoint where this gap originates, we perform controlled ablations that selectively switch individual operands back to BF16 on a 100M-parameter proxy model.
In particular, we manage operand-level BF16 restoration for feed-forward computation (FPROP), gradient computation with respect to activations (DGRAD), and gradient computation with respect to weights (WGRAD) to determine which components are responsible for the convergence discrepancy between NVFP4 and BF16. This analysis shows that quantization error in the forward pass is a primary cause of the NVFP4--BF16 training-loss gap (\S\ref{sec:diagnosis}).

\begin{figure}[t]
\centering
\includegraphics[width=0.72\columnwidth]{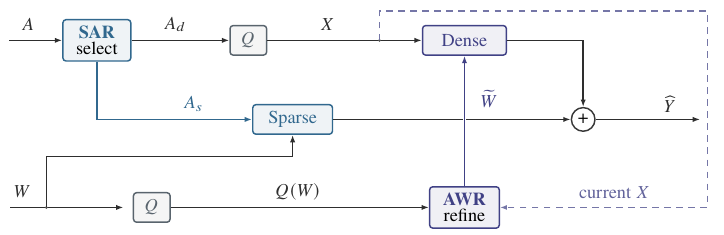}
\caption{ResRound forward path. \sar{} splits $A$ into a dense NVFP4 component $X=Q(A_d)$ and a sparse BF16 residual $A_s$; \awr{} reuses $X$ to refine the temporary weight from $Q(W)$ to $\widetilde W$. The two output paths are accumulated without changing the master weights or backward computation.}
\label{fig:overview}
\end{figure}

Motivated by the observation, we propose \method{} (\S\ref{sec:method}), a forward-pass error-correction approach for native NVFP4 training with error compensation by sparse activation residuals (\sar) and activation-aware weight rounding (\awr) as shown in Fig.~\ref{fig:overview}. 
First, \sar{} (\S\ref{subsec:sar}) splits the input ($A$) into two matrices, $A_d$ and $A_s$, that is, $A=A_d+A_s$, where $A_s$ is called the BF16 residual (or outlier). Thus, the original $A\times W^\top$ ($W$ is the weight of a linear layer) becomes
\begin{equation}
    A\times W^\top= (A_d + A_s)\times W^\top = A_d\times W^\top + A_s \times W^\top,
\end{equation}
where $A_d \times W^\top$ is conducted with NVFP4. That is
\begin{equation}\label{equ:sar}
    A\times W^\top\approx Q(A_d)\times Q(W^\top) + A_s \times W^\top,
\end{equation}
where $Q(\cdot)$ denotes an FP4 quantization operator (e.g., NVFP4). In \sar{}, we require that the approximation error in Eq.~\ref{equ:sar} be minimized, while also keeping the overhead of choosing $A_s$ and computing $A_s\times W^\top$ low. To achieve this, we introduce a sorting-free, two-sided thresholding scheme that selects large mean-centered activation deviations into the sparse BF16 residual.

Second, we propose activation-aware weight rounding (\awr{}) (\S\ref{subsec:awr}), which reuses the same $X=Q(A_d)$ to update only the temporarily quantized weights, refining $Q(W)$ into $\widetilde{W}$. This allows us to compute the native dense product $X\widetilde{W}^{\mathsf{T}}$ together with the sparse correction $A_sW^{\mathsf{T}}$, while preserving the original NVFP4 scaling scheme, the master weights, and the backward pass.

Third, to make \method{} practical for end-to-end throughput gains, we develop a fused kernel (\S\ref{subsec:kernel}) that combines residual selection, activation quantization, NVFP4 GEMM, and outlier BF16 GEMM, thereby fully exploiting GPU compute resources.

On eight NVIDIA Blackwell GPUs, our experiments demonstrate that \method{} delivers \(1.33\times\)/\(1.30\times\) higher throughput than BF16 on Llama 2 7B/Llama 3.1 8B, while maintaining 96.6\%/96.3\% of \te{}'s throughput. In addition, on GPT-2 345M and Llama 1.24B, it recovers 30.7\% and 40.0\% of the late-stage \te{}--BF16 loss gap, respectively.

\section{Related Work}\label{sec:relatedwork}

\textbf{Low-precision training.}
Prior work has co-designed numerical formats, scaling, and data flow to move Transformer training from 8 to 4 bits.
FP8 shows that 8-bit floating-point training can preserve accuracy, and FP8-LM extends reduced precision to gradients, optimizer states, and distributed execution; SwitchBack and Jetfire instead develop INT8 linear layers and per-block INT8 data flow~\cite{micikevicius2022fp8,peng2023fp8lm,wortsman2023switchback,xi2024jetfire}.
Moving below 8 bits requires stronger distribution and gradient control: INT4 training and HALO combine Hadamard transforms with gradient-aware quantization or low-precision kernels, while MXFP4, \quartet{}, and \tjet{} advance FP4/NVFP4 training through microscaling, improved gradient estimation, oscillation control, and outlier handling~\cite{xi2023int4,ashkboos2025halo,tseng2025mxfp4,quartetii2026,tetrajetv2}.
ResRound retains the native NVFP4 GEMMs and existing backward recipe and instead targets the remaining forward-pass error at the granularity of individual activation values and selected E2M1 rounding decisions.

\textbf{Forward outlier handling.}
Methods for forward outliers either redistribute the tensor or isolate a small exceptional subset.
SmoothQuant and Atom reshape quantization ranges through scaling or mixed precision, while QuaRot and SpinQuant use fixed or learned rotations~\cite{xiao2023smoothquant,zhao2024atom,ashkboos2024quarot,liu2025spinquant}.
LLM.int8() and QUIK instead keep selected outlier features or channels in higher precision; training-time variants include residual compensation in FP4-OCC and frozen high-precision channels in \tjet{} OutControl~\cite{dettmers2022llmint8,ashkboos2024quik,wang2025fp4occ,tetrajetv2}.
\sar{} follows the isolation strategy but changes its granularity and timing: it reselects individual values for every current input, removes them before NVFP4 block-scale estimation, and restores their BF16 contribution through a sparse path fused with the dense GEMM.

\textbf{Data-dependent weight quantization.}
Calibration-based methods optimize weight quantization through reconstruction, salience protection, or sparse exceptions.
AdaRound, BRECQ, GPTQ, FlexRound, and OmniQuant optimize rounding, scales, clipping, or layer/block reconstruction, while AWQ protects weights identified as salient by activation statistics~\cite{nagel2020adaround,li2021brecq,frantar2022gptq,lee2023flexround,shao2024omniquant,lin2024awq}.
SpQR and SqueezeLLM store sensitive weights as sparse high-precision exceptions, whereas FAAR learns NVFP4-specific rounding through separate alignment and fine-tuning~\cite{dettmers2024spqr,kim2024squeezellm,li2026faar}.
\awr{} instead operates online and is tied to the current master-weight version: it uses current quantized activations to construct a temporary quantized weight under the fixed native scales and E2M1 codebook, without a separate calibration set, trainable rounding state, or persistent weight changes.

\section{Precision Bottleneck Diagnosis}\label{sec:diagnosis}

For an input activation $A$, weight $W$, and output gradient $dY$, a Transformer linear layer comprises three matrix multiplications:
\[
Y=AW^\top,\qquad dA=dY\,W,\qquad dW=dY^\top A.
\]
We refer to these products as forward propagation (FPROP), input-gradient computation (DGRAD), and weight-gradient computation (WGRAD), respectively.
The native NVFP4 recipe in NVIDIA Transformer Engine quantizes their operands using fine-grained scaling and the E2M1 data format, then executes the resulting dense GEMMs on Tensor Cores~\cite{nvidiaTE}.
Because quantization enters these products through different operands, the final training loss alone does not reveal which operand is the dominant source of the native NVFP4--BF16 convergence gap.
We therefore restore one operand at a time to BF16 as a controlled intervention for diagnosing the native NVFP4 linear layer.

\begin{figure}[t]
\centering
\includegraphics[width=0.70\columnwidth]{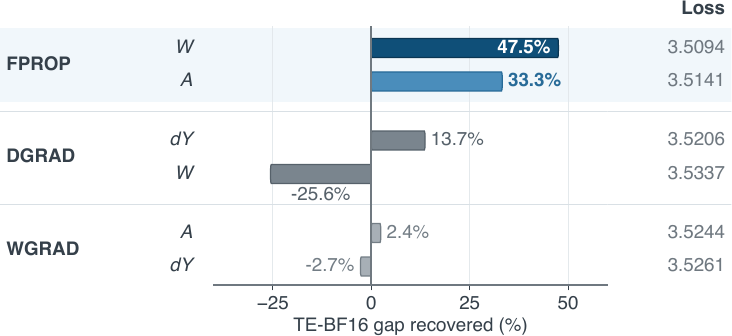}
\caption{Operand-wise BF16 restoration, one operand per run. Bars show the fraction of the final-500-step \te{}--BF16 mean-loss gap closed; values at right report mean loss. $A$, $W$, and $dY$ denote the input activation, weight, and output gradient. BF16 and \te{} reference losses are 3.4919 and 3.5252.}
\label{fig:operand}
\end{figure}

Starting from the full \te{} baseline configuration, we run six controlled interventions on a 100M-parameter proxy for 6,000 steps, restoring exactly one operand in FPROP, DGRAD, or WGRAD to BF16 in each run.
Initialization, data order, optimizer, training schedule, and all other operand formats remain fixed.
Figure~\ref{fig:operand} reports the mean validation loss over steps 5,500--6,000 and the fraction of the corresponding \te{}--BF16 gap closed by each intervention.

Restoring the FPROP weight and input to BF16 closes 47.5\% and 33.3\% of the gap, respectively, substantially more than applying the same intervention to the backward operands.
Negative recovery values for the DGRAD weight and WGRAD output gradient further confirm that these results are conditional interventions under the full NVFP4 recipe, rather than a monotonic or additive decomposition of quantization error; isolated precision changes may interact with the remaining training recipe.
Their relative magnitudes nevertheless identify forward quantization as a valuable correction target and motivate our subsequent treatment of activation and weight errors with \sar{} and \awr{}.

\section{\method{}: Accurate and Efficient Compensation}\label{sec:method}

\subsection{Sparse Activation Residual}\label{subsec:sar}

Retaining the entire activation tensor in BF16 would address the diagnosed activation quantization error in the forward pass but forfeit the efficiency of native low-precision matrix multiplication.
We instead introduce sparse activation residuals (\sar{}), which remove a small set of activations with large deviations from the current mean before quantization and reconstruct their contribution through a sparse BF16 path.

\subsubsection{Sparse Residual Decomposition}

For a linear layer with input activation $A\in\mathbb{R}^{m\times k}$ and weight $W\in\mathbb{R}^{n\times k}$, \sar{} constructs a binary mask $M\in\{0,1\}^{m\times k}$ from the current activation and decomposes the input as
\begin{equation}
 A_s=M\odot A,\qquad A_d=(1-M)\odot A,\qquad X=Q(A_d).
 \label{eq:split}
\end{equation}
Here $A_s$ contains the selected entries in a sparse BF16 representation, $A_d$ contains the remaining activations, and $Q(\cdot)$ denotes native NVFP4 quantization.

The \sar{} forward output is
\begin{equation}
 \widehat Y_{\rm SAR}=XQ(W^\top)+A_sW^\top+b.
 \label{eq:sar-output}
\end{equation}
The main product $XQ(W^\top)$ remains a dense NVFP4 Tensor Core GEMM, while $A_sW^\top$ uses the BF16 master weight to restore the selected activation contribution.
Removing $A_s$ before quantization has two effects: the selected tail values bypass E2M1 quantization, and the remaining values are quantized with less distortion from extreme entries in their shared scaling blocks.
The realized residual density $\rho=\lVert M\rVert_0/|A|$ is the fraction of selected entries among the $|A|=mk$ activation elements and governs the trade-off between correction accuracy and sparse-path cost.

\subsubsection{Current-Input Residual Selection}

\begin{figure*}[t]
\centering
\includegraphics[width=0.90\textwidth]{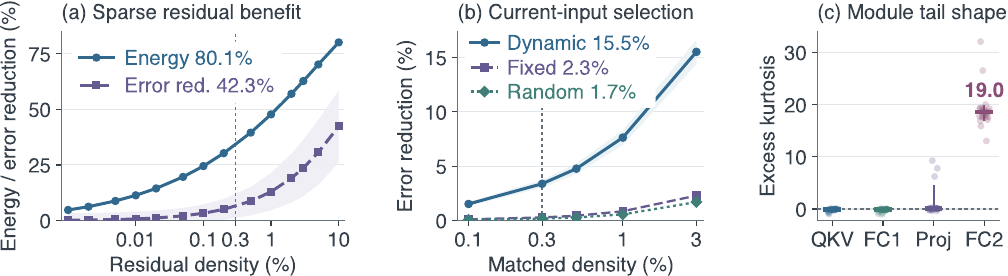}
\caption{Evidence for sparse current-input correction on Llama 3 8B captures from eight layers and three training stages. \textbf{(a)} Activation energy captured by dynamic Top-$k$ and the resulting output-error reduction. \textbf{(b)} Matched-density output-error reduction for dynamic Top-$k$, frozen channels, and random elements. \textbf{(c)} Module-wise excess kurtosis; zero is the Gaussian reference. Shading shows one standard deviation in (a) and the standard error over 96 inputs in (b).}
\label{fig:sar-motivation}
\end{figure*}

We first use exact dynamic Top-$k$ to assess whether activation quantization error admits sparse correction.
For each captured input and target density, the selector chooses the entries with the largest $|A_{ij}|$ and evaluates the correction in Eq.~\ref{eq:sar-output}.
Figure~\ref{fig:sar-motivation}(a) summarizes Transformer forward-pass inputs captured at early, middle, and late stages of Llama 3 8B training.
The largest 0.1\% of activations carry 24.5\% of the activation $L_2$ energy on average, and the largest 1\% carry 47.7\%.
Correspondingly, the relative $L_2$ error of the layer output decreases monotonically with residual density; retaining only 0.1\% reduces the error from 0.1393 to 0.1348.
These results show that a small high-magnitude residual can recover part of the benefit of full BF16 activations while leaving the dominant computation on the dense NVFP4 path.

Energy concentration alone does not imply that a fixed high-precision support is sufficient.
We therefore compare exact dynamic Top-$k$ with two matched-density controls on 96 saved inputs: channels ranked once by $L_2$ energy using a disjoint calibration capture and then frozen, and uniformly sampled random elements.
Across target densities from 0.1\% to 3\%, dynamic Top-$k$ increases the mean output-error reduction from 1.52\% to 15.52\%, compared with 0.11--2.29\% for fixed channels and 0.06--1.70\% for random elements (Figure~\ref{fig:sar-motivation}(b)).
It yields lower error than each control in 479 of the 480 input--density comparisons, motivating a mask recomputed from each current activation rather than a permanently assigned set of high-precision channels.

Exact Top-$k$ provides an accuracy reference but requires sorting each activation tensor.
For training, \sar{} instead maps a two-sided reference tail probability $\rho_{\rm ref}$ to a sorting-free threshold on mean-centered activation magnitudes using the current activation mean $\mu_A$, standard deviation $\sigma_A$, and the standard-normal cumulative distribution function $\Phi$:
\begin{equation}
 \begin{aligned}
 \tau(A;\rho_{\rm ref})&=\sigma_A\Phi^{-1}(1-\rho_{\rm ref}/2),\\
 M_{ij}&=\mathbf{1}\!\left[|A_{ij}-\mu_A|\geq \tau(A;\rho_{\rm ref})\right].
 \end{aligned}
 \label{eq:threshold}
\end{equation}
A normal distribution with the current mean and standard deviation serves only as a calibration reference; it is not imposed on the activation distribution.
At matched realized densities, replacing exact Top-$k$ with this rule changes the module-level output-error reduction by at most 0.03 percentage points at the $\rho_{\rm ref}=0.3\%$ working point.

\subsubsection{Tail-Adaptive Residual Allocation}

Activation tails differ systematically across Transformer modules.
Figure~\ref{fig:sar-motivation}(c) shows that QKV and FC1 remain close to the Gaussian kurtosis reference, Proj is mildly heavy-tailed, and FC2 exhibits a pronounced heavy tail across layers and training stages.
Under the common standardized threshold in Eq.~\ref{eq:threshold}, approximately Gaussian activations yield $\rho\approx\rho_{\rm ref}$.
On the captured inputs, heavier-tailed modules place more mean-centered deviations beyond the same threshold and therefore receive larger realized residual densities.
The same reference probability thus induces an input- and module-adaptive residual density without sorting or module-specific ratios.

Tail heaviness alone, however, does not establish that a larger residual allocation is useful.
Table~\ref{tab:sar-tail-adaptive-budget} therefore pairs the distributional evidence with a matched module-wise density sweep.
Let $G_r$ denote the reduction in output relative-$L_2$ error under exact dynamic Top-$k$ at fixed density $r$, and let $\Delta G/\Delta\rho=(G_3-G_{0.3})/(3-0.3)$ measure the marginal reduction per added density percentage point over the 0.3--3\% interval.

\begin{table}[t]
\centering
\setlength{\tabcolsep}{3.5pt}
\begin{tabular}{lrrrrrr}
\toprule
Module & Kurt. & $G_{.3}$ & $G_3$ & $\Delta G/\Delta\rho$ & $\rho_N$ & $G_N$ \\
\midrule
QKV  & $-0.17$ & 1.23 & 8.91  & 2.84 & 0.22\% & 0.98 \\
FC1  & $-0.21$ & 1.19 & 8.72  & 2.79 & 0.20\% & 0.89 \\
Proj & 0.98    & 1.77 & 10.19 & 3.12 & 0.35\% & 2.15 \\
FC2  & 18.97   & 9.32 & 34.27 & 9.24 & 2.47\% & 31.09 \\
\bottomrule
\end{tabular}
\caption{Module tails and residual allocation. ``Kurt.'' is mean excess kurtosis; $G_{.3}$ and $G_3$ are output-error reductions (\%) under dynamic Top-$k$. $\rho_N$ and $G_N$ are the density and reduction under the normal-reference threshold with $\rho_{\rm ref}=0.3\%$. Each row averages 24 inputs.}
\label{tab:sar-tail-adaptive-budget}
\end{table}

At the same 0.3\% budget, FC2 provides a 9.32\% error reduction, compared with 1.77\% for the next-best module, Proj, indicating that its most extreme activations are particularly valuable.
More importantly, increasing the density from 0.3\% to 3\% yields 9.24 additional error-reduction points per density percentage point for FC2, 2.96$\times$ the upper bound of 3.12 for the other modules.
Consistent with this difference, the normal-reference rule assigns FC2 a 2.47\% realized density and obtains a 31.09\% error reduction, while assigning 0.20--0.35\% to the other modules.
The 2.47\% density is an observed allocation under the common threshold, not a claimed optimum.

\subsection{Activation-Aware Weight Rounding}\label{subsec:awr}

\subsubsection{Activation-Conditioned Rounding Objective}

With or without \sar{}, the dense path of an NVFP4 linear layer multiplies a quantized activation $X$ by a quantized weight.
Native round-to-nearest (RTN) initializes the quantized weight as $Q(W)$ by minimizing the elementwise weight-space error $\lVert\bar W-W\rVert_F^2$ over legal E2M1 codes under the fixed native scales.
The corresponding layer-output error, however, is
\begin{equation}
 \mathcal L_W(\bar W;X)
 =\left\lVert X(\bar W-W)^\top\right\rVert_F^2.
 \label{eq:weightobjective}
\end{equation}
Because input channels differ in energy and correlation, these objectives need not agree; they coincide only under effectively isotropic activation weighting.
Together with the diagnostic evidence in Figure~\ref{fig:operand} that weight quantization in the forward pass is a valuable correction target, this mismatch motivates activation-aware weight rounding (\awr{}).
\awr{} follows the reconstruction principle of data-dependent rounding~\cite{nagel2020adaround,frantar2022gptq} and uses Eq.~\ref{eq:weightobjective} as its rounding objective.
\awr{} starts from the RTN weight $Q(W)$, reconsiders only a small subset of E2M1 up/down rounding decisions, and produces a temporary forward weight $\widetilde W$.
Without \sar{}, it uses the baseline activation $X=Q(A)$; with both components enabled, it reuses $X=Q(A_d)$ from Eq.~\ref{eq:split}, yielding $\widehat Y=X\widetilde W^\top+A_sW^\top+b$.
Only the temporary forward quantized weight is modified; the native NVFP4 scales, E2M1 codebook, packed layout, master weights, optimizer, DGRAD, WGRAD, and communication tensors remain unchanged.

\subsubsection{Bounded Up/Down Rounding Optimization}

\awr{} avoids a costly search over the full E2M1 codebook by restricting each RTN-quantized weight to the other legal endpoint of the same quantization interval.
For a given output row, let its master and quantized weights be the column vectors $w$ and $q$, respectively, let $e=q-w$ be the quantization error, and let $r=X_se$ be the output residual on the activation sample $X_s$.
Moving coordinate $j$ to the other endpoint changes its value by a signed amount $\delta$.
Writing $x_j=X_{s,:,j}$, the residual becomes $r+\delta x_j$, and the change in reconstruction error is
\begin{equation}
 \Delta\ell_j
 =2\delta x_j^\top r+\delta^2\lVert x_j\rVert_2^2.
 \label{eq:delta}
\end{equation}
The first term measures whether the candidate offsets the current output residual, while the second penalizes the change according to the sampled channel energy.
An endpoint farther from the original weight can therefore be preferable whenever it yields $\Delta\ell_j<0$.

Forming a full activation Gram matrix for every layer would be expensive.
\awr{} instead samples $S=1{,}024$ strided rows from $X$ and partitions the input dimension into 128-channel groups.
For group $g$, it forms $G_g=X_{s,g}^\top X_{s,g}$ and defines a shrinkage approximation $\widetilde G_g$ that preserves the diagonal and scales the off-diagonal entries by $0.5$, regularizing cross-channel correlations estimated from a finite sample.
It then approximates $x_j^\top r$ in Eq.~\ref{eq:delta} by $(\widetilde G_g e_g)_j$ and ranks the rounding candidates accordingly.
For each weight row and 128-channel group, at most two code changes are proposed sequentially, limiting the maximum code-change ratio to 1.5625\%; after the first change, \awr{} updates the residual before scoring the second.

\subsubsection{Full-Row Acceptance Check}

Grouped candidate scoring uses a local shrinkage approximation and omits cross-group correlations.
Every proposed row update is therefore checked against the exact full-width residual on $X_s$.
Let the column vector $d$ denote its sparse rounding update; the row is accepted only if
\begin{equation}
 \lVert r+X_s d\rVert_2^2
 < (1-\epsilon)\lVert r\rVert_2^2.
 \label{eq:guard}
\end{equation}
Here $\epsilon\in[0,1)$ is a dimensionless relative acceptance margin.
Candidates that fail this check are reverted.
Because the Frobenius objective separates over weight rows, accepted updates cannot increase the full sampled-matrix objective and strictly decrease it whenever at least one row is accepted; the formal proof is provided in the supplementary material.
We select $\epsilon$ together with the preceding sampling, grouping, and search hyperparameters using activation samples from the 100M-parameter proxy and keep them fixed in all subsequent experiments.

\begin{figure}[t]
\centering
\includegraphics[width=0.66\columnwidth]{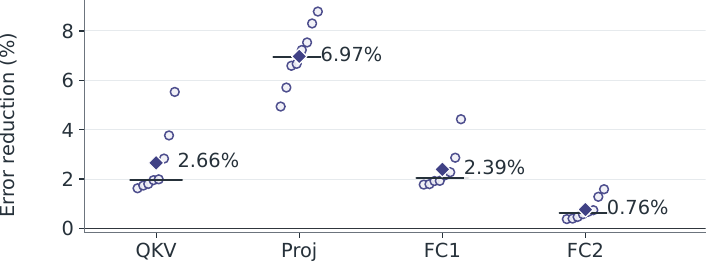}
\caption{Output-error reduction from fixed-scale up/down rounding. Circles are saved forward-layer instances; diamonds and horizontal segments are module means and medians. \awr{} changes at most 1.56\% of weight codes while retaining the NVFP4 scales.}
\label{fig:awr-adjacent-probe}
\end{figure}

The acceptance check applies to the current activation sample and does not by itself imply improvement on future batches.
We therefore evaluate the corrected weights on separate saved Transformer forward inputs and report the results by module type in Figure~\ref{fig:awr-adjacent-probe}.

\begin{figure*}[t]
\centering
\includegraphics[width=0.90\textwidth]{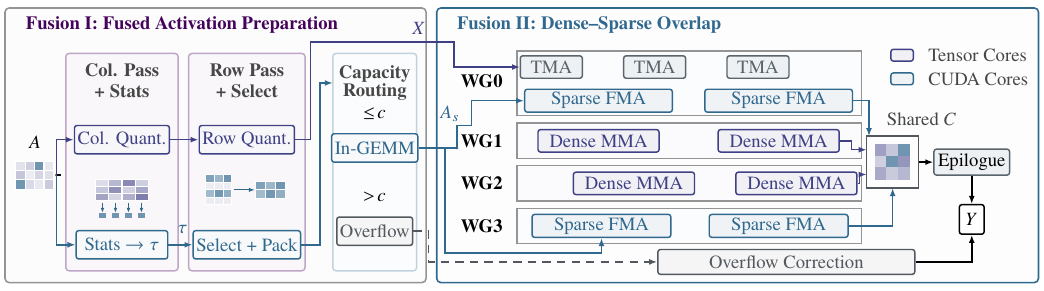}
\caption{Efficient \sar{} execution. \emph{Left:} statistics, thresholding, and sparse packing are fused into activation quantization, producing $Q(A_d)$ and $A_s$. \emph{Right:} capacity-bounded CUDA Core correction overlaps the Tensor Core GEMM; both paths accumulate into a shared tile, and only per-row overflow is handled serially.}
\label{fig:overlap-design}
\end{figure*}

With at most 1.56\% of weight codes changed, output reconstruction error decreases in all four module types; the overall arithmetic mean and median reductions are 3.19\% and 1.97\%, respectively.
Proj improves the most, while FC2 has a smaller benefit.
Thus, \awr{} improves reconstruction by correcting a small set of rounding directions that are mismatched to the current activations.
Because \awr{} yields a smaller reconstruction gain on FC2 while still incurring construction overhead, the training configuration applies it only to QKV, attention projection, and FC1; FC2 retains native RTN.

\subsection{Efficient ResRound Kernel Design}\label{subsec:kernel}

\noindent\textbf{Fused Activation Preparation.}
Dynamic activation selection would be expensive if implemented as a standalone operator because it would require an additional pass over the activations and would place selection and sparse-metadata construction on the critical path.
ResRound instead integrates threshold selection and sparse-record packing into the mandatory NVFP4 activation quantization path.
For an input activation $A$, the column-wise pass collects its mean and variance together with the NVFP4 quantization statistics and derives the current threshold $\tau$.
The subsequent row-wise pass produces the dense NVFP4 activation $X=Q(A_d)$ while comparing each mean-centered magnitude with $\tau$ and writing selected values and their indices to the sparse BF16 residual $A_s$.

To bound the sparse work admitted to the main GEMM, ResRound assigns each activation row a capacity $c$.
Up to $c$ selected entries are routed to the overlapped in-GEMM path, while excess entries are written to an overflow buffer and corrected by a follow-up kernel.
The capacity affects only where the sparse work is scheduled: no selected activation is discarded.

\noindent\textbf{Overlapped Tensor Core/CUDA Core Execution.}
Let $W_f=Q(W)$ for \sar{} alone and $W_f=\widetilde W$ for complete ResRound.
Because both weights use the same native NVFP4 packed layout, they share the same dense kernel.
As shown in Figure~\ref{fig:overlap-design}, ResRound keeps the dense NVFP4 product $XW_f^\top$ on Tensor Cores while assigning the BF16 sparse correction $A_sW^\top$ to CUDA Cores.
The two paths execute concurrently in the same kernel and accumulate directly into a shared output tile, avoiding both a serialized sparse GEMM and an intermediate correction tensor.

Let $T_{\rm SQ}$ denote the fused select--quantize latency, $T_{\rm TC}$ the dense Tensor Core GEMM latency, $T_{\rm CC}^{\rm cap}$ the capacity-bounded sparse-correction latency, and $T_{\rm overflow}$ the latency of correcting the remaining selected entries.
The overlapped critical path is approximated by
\begin{equation}
 T_{\rm overlap}
 \approx T_{\rm SQ}
 +\max\!\left(T_{\rm TC},T_{\rm CC}^{\rm cap}\right)
 +T_{\rm overflow}.
 \label{eq:overlap-cost}
\end{equation}
When $T_{\rm CC}^{\rm cap}$ does not exceed $T_{\rm TC}$ and the overflow workload is small, most of the sparse-correction cost is hidden behind the dense GEMM, leaving only the overflow correction term on the critical path.

\noindent\textbf{Amortized AWR construction.}
\awr{} reuses the quantized activation $X$ already produced for the dense GEMM and constructs one temporary quantized weight for the $R$ forward microbatches that share the same master-weight version, amortizing a construction cost of $T_{\rm AWR}$ to $T_{\rm AWR}/R$ per call.

\section{Evaluation}\label{sec:evaluation}

\subsection{Experimental Setup}
Evaluating low-precision training presents two distinct scaling requirements. Establishing the numerical effect of a quantization intervention requires sufficiently long matched training trajectories, whereas establishing its systems practicality requires realistic large-model GEMM shapes, memory behavior, and distributed execution. We therefore evaluate these two aspects separately: we conduct long-horizon matched pretraining experiments on GPT-2 345M and Llama 1.24B to isolate convergence behavior, and evaluate activation statistics and end-to-end execution on Llama/Qwen models up to 14B parameters. 

\noindent\textbf{Training quality.}
We use the same 100M-parameter C4-like proxy for hyperparameter selection, training it for 6,000 steps.
The selected reference tail probability $\rho_{\rm ref}$ for \sar{} and the \awr{} hyperparameters are held fixed in all subsequent experiments.
We then conduct end-to-end comparisons on GPT-2 345M trained on 9B OpenWebText tokens and Llama 1.24B trained on 25B tokens.
Matched runs include BF16, \te{}, \quartet{}, \tjet{}, \sar{}, \awronly{}, and complete ResRound, and we report the mean loss over the final 5\% of training (the final-5\% mean loss), final loss, and recovery of the \te{}--BF16 gap.
All methods use the same training and evaluation protocol; full configurations are provided in the supplementary material.

\noindent\textbf{Timing setup.} 
We measure complete training-step time for Llama 2 7B/13B, Llama 3.1 8B, and Qwen2.5 14B on eight NVIDIA RTX PRO 6000 Blackwell GPUs, using sequence length 4,096, tensor parallelism 2, and data parallelism 4.
All methods share the same launcher and parallel configuration; the complete timing protocol is provided in the supplementary material.

\subsection{End-to-End Pretraining}

\begin{figure}[t]
\centering
\includegraphics[width=0.92\columnwidth]{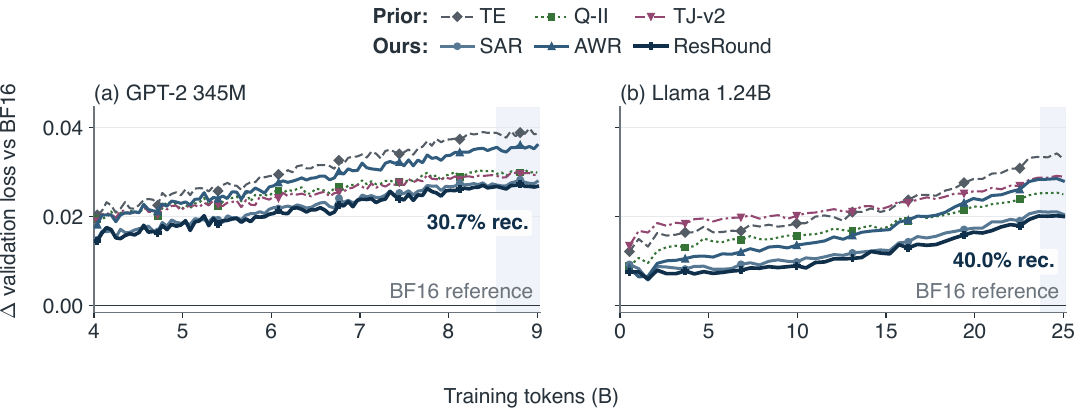}
\caption{Validation-loss gap to matched BF16 for all methods. \textbf{(a)} GPT-2 345M from 4B to 9B tokens. \textbf{(b)} Llama 1.24B under the 25B-token recipe.}
\label{fig:main-quality}
\end{figure}

Figure~\ref{fig:main-quality} compares complete ResRound, its component variants, and prior NVFP4 methods against matched BF16 runs on GPT-2 345M and Llama 1.24B.

\noindent\textbf{GPT-2 345M. }
Complete ResRound attains a final-5\% mean loss of 2.9553 and a final loss of 2.9526, recovering 30.7\% of the late-stage \te{}--BF16 gap.
The corresponding final-5\% mean losses for \te{}, \quartet{}, and \tjet{} are 2.9672, 2.9585, and 2.9580, respectively; complete ResRound improves gap recovery by 6.9 percentage points over \tjet{}, the best-performing prior NVFP4 baseline in this setting.

\noindent\textbf{Llama 1.24B. }
Complete ResRound attains a final-5\% mean loss of 2.5835 and a final loss of 2.5902, recovering 40.0\% of the late-stage \te{}--BF16 gap.
Under the same 25B-token recipe, the final-5\% mean losses of \te{}, \quartet{}, and \tjet{} are 2.5968, 2.5886, and 2.5923, respectively.
The completed \tjet{} run has a final loss of 2.5991 and recovers 13.5\% of the late-stage \te{}--BF16 gap.
Relative to \quartet{}, the best-performing prior NVFP4 baseline in this setting, complete ResRound lowers the final-5\% mean loss by 0.0051 and improves gap recovery by 15.3 percentage points.

\subsection{Ablation Studies}
\label{sec:component-ablation}

We next use the component curves in Figure~\ref{fig:main-quality} to isolate the contributions of \sar{}, \awr{}, and their combination, following the forward-pass activation and weight targets identified by the operand-wise restoration study.

\noindent\textbf{SAR.}
From 5B tokens onward on GPT-2 345M, \sar{} outperforms \te{}, \quartet{}, and \tjet{} at all 123 matched validation points and recovers 28.7\% of the late-stage \te{}--BF16 gap; on Llama 1.24B, it recovers 37.7\%.
Additional residual-budget sweeps are provided in the supplementary material.

\noindent\textbf{AWR-only.}
\awronly{} recovers 8.3\% and 15.4\% of the late-stage \te{}--BF16 gap on GPT-2 345M and Llama 1.24B, respectively.
On Llama 1.24B, its final-5\% mean loss is 2.5917 and its final loss is 2.5982.
Together with the full-row acceptance results in Figure~\ref{fig:awr-adjacent-probe}, these matched runs show that the local reduction in output reconstruction error achieved by \awr{} translates into improved long-horizon training quality.

\noindent\textbf{Combination.}
On GPT-2 345M, complete ResRound recovers 2.0 percentage points more of the late-stage \te{}--BF16 gap than \sar{} alone and 22.4 percentage points more than \awronly{}.
On Llama 1.24B, it recovers 2.3 percentage points more than \sar{} alone and 24.6 percentage points more than \awronly{}.
Thus, the combination provides a clear gain over both components at both scales.

\subsection{Efficiency Results}

\subsubsection{Dense--Sparse Overlap}

Following the execution design in Figure~\ref{fig:overlap-design}, paired component measurements at a controlled 0.3\% global Top-$k$ density show that the complete overlapped path is 1.25--1.36$\times$ faster than dense plus serial correction, hides 55.1--65.4\% of the serial-correction increment, and processes 97.4--99.4\% of selected entries inside the capacity-bounded in-GEMM path.
Complete per-shape timings, numerical-difference checks, and the measurement protocol are reported in the supplementary material.
These fixed-density microbenchmarks isolate the overlap mechanism and do not represent every runtime-selected tensor.
Under the dynamic selector, FC2 reaches a mean realized density of 2.47\%, for which the capacity-bounded path does not fully hide the sparse correction.
We therefore quantify the remaining system cost using the complete-step measurements below, which include runtime selection, sparse packing, and overflow processing.

\subsubsection{End-to-End Training Efficiency}
\label{sec:e2e-efficiency}
\begin{figure}[!htbp]
\centering
\includegraphics[width=0.66\columnwidth]{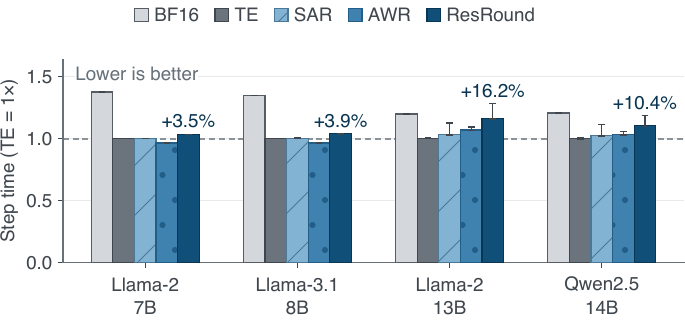}
\caption{Normalized 8-GPU training-step time. Bars show medians over 40 timed steps after 20 warmup steps, error bars span the 10th--90th percentiles, and labels report ResRound overhead; each \te{} median is normalized to 1.}
\label{fig:e2e-step-time}
\end{figure}

Figure~\ref{fig:e2e-step-time} reports complete training-step measurements including fused preparation, dispatch, dense and sparse computation, communication, backward computation, optimizer work, and \awr{} construction.
On the 7B and 8B models, the \sar{} and \te{} median step times differ by less than 0.1\%, while ResRound increases step time by 3.5\% and 3.9\% and retains 96.6\% and 96.3\% of \te{} throughput.
On the 13B and 14B models, its overhead is 16.2\% and 10.4\% (86.1\% and 90.5\% throughput), yet it remains 3.1\% and 8.5\% faster than BF16.
Across all four configurations, ResRound reduces BF16 step time by 3.1--24.9\%.
Because the 13B and 14B configurations use smaller micro/global batch sizes of 1/8 under the fixed eight-GPU resource budget, we treat them as resource-constrained measurements rather than evidence of a general model-scaling trend.

\FloatBarrier
\section{Conclusion}

Operand-wise BF16 restoration identifies forward activation and weight quantization as major contributors to the native NVFP4--BF16 training-quality gap.
ResRound addresses these errors through two complementary mechanisms: \sar{} preserves large mean-centered activation deviations in a sparse BF16 residual path, while \awr{} uses current quantized activations to revise selected E2M1 up/down decisions for temporary forward weights under fixed native scales.
ResRound closes 30.7\% and 40.0\% of the late-stage \te{}--BF16 loss gap on GPT-2 345M and Llama 1.24B, respectively.
Its fused implementation delivers \(1.33\times\) and \(1.30\times\) the BF16 throughput on Llama 2 7B and Llama 3.1 8B while retaining more than 96\% of \te{} throughput, demonstrating that targeted forward-error correction can improve training quality with modest systems overhead.
Our training-quality study covers GPT-2 345M and Llama 1.24B; evaluation at larger model scales and over longer pretraining runs remains future work.

{\small
\bibliographystyle{plainnat}
\bibliography{aaai2027}
}

\clearpage
\setcounter{secnumdepth}{1}
\appendix
\raggedbottom
\begin{center}
  {\LARGE\bfseries Supplementary Material}\par
  \vspace{6pt}
  {\large ResRound: Improving Native NVFP4 Training via Sparse Activation Residuals and Activation-Aware Weight Rounding}
\end{center}
\vspace{0.5em}

This supplement follows the main paper: Section~A documents the data, training, evaluation, software, and \awr{} settings; Section~B reports additional quality results; Sections~C--D provide the theoretical analyses; Sections~E--F cover implementation and efficiency; and Section~G states the empirical and systems scope.

\section{Experimental Configurations and Reproducibility}

\subsection{Models and Training Settings}

Within each model scale, all methods share the architecture, tokenizer, data order, initialization, optimizer, schedule, batches, training budget, and BF16 validation path.
Table~\ref{tab:supp-architectures} lists the quality models.
The 100M proxy and Llama use RoPE, RMSNorm, SwiGLU, and standard multi-head attention; GPT-2 uses learned absolute positions, LayerNorm, and OpenAI GELU.
Their effective tokenizer vocabularies contain 128,256, 32,000, and 50,257 entries, respectively.

\begin{table}[!htbp]
\centering
\footnotesize
\setlength{\tabcolsep}{3.2pt}
\begin{tabular}{lrrrrr}
\toprule
Model & Layers & $d_{\rm model}$ & $d_{\rm FFN}$ & Heads & Seq. \\
\midrule
100M proxy  & 8  & 1,024 & 2,816 & 8  & 512 \\
GPT-2 345M & 24 & 1,024 & 4,096 & 16 & 1,024 \\
Llama 1.24B & 22 & 2,048 & 5,504 & 16 & 2,048 \\
\bottomrule
\end{tabular}
\caption{Quality-model architectures. $d_{\rm model}$ and $d_{\rm FFN}$ are the hidden and feed-forward dimensions.}
\label{tab:supp-architectures}
\end{table}

Table~\ref{tab:supp-training} reports the corresponding training settings.
The 100M proxy runs for 6,000 steps, corresponding to approximately 1.57B tokens at its global batch and sequence length.
GPT-2 and Llama are trained for 9B and 25B tokens, respectively; rounding the requested token budget to complete global batches gives 17,167 and 47,684 optimizer steps.
All three configurations use Adam with $\beta_1=0.9$, $\beta_2=0.95$, weight decay 0.1, gradient clipping at 1.0, and cosine learning-rate decay.
All three use Adam $\epsilon=10^{-8}$.
The learning-rate arrow in the table denotes decay from the peak to the minimum value.
The headline \sar{} and ResRound quality configurations use
$\rho_{\rm ref}=0.3\%$, matching the main paper. The 100M
component-robustness study is an auxiliary fixed-setting evaluation at
$\rho_{\rm ref}=0.1\%$ for \sar{} and ResRound across all three seeds.
Both settings limit \awr{} rounding changes to 1.5625\%.

\begin{table}[!htbp]
\centering
\footnotesize
\setlength{\tabcolsep}{1.9pt}
\begin{tabular}{lrrrrl}
\toprule
Model & $\mu$/G & Steps & Tokens & Warm. & Peak/min LR \\
\midrule
100M proxy  & 64/512 & 6,000  & 1.57B & 600   & $9\!\times\!10^{-4}/9\!\times\!10^{-5}$ \\
GPT-2 345M & 32/512 & 17,167 & 9B    & 1,716 & $3\!\times\!10^{-4}/3\!\times\!10^{-5}$ \\
Llama 1.24B & 16/256 & 47,684 & 25B   & 476   & $3\!\times\!10^{-4}/3\!\times\!10^{-5}$ \\
\bottomrule
\end{tabular}
\caption{Quality-training settings. $\mu$/G denotes micro/global batch size in sequences.}
\label{tab:supp-training}
\end{table}
\FloatBarrier

\subsection{Data and Preprocessing}

The 100M C4-like proxy label denotes the locally indexed English-Wikipedia--OpenWebText mixture used exclusively for operand restoration and hyperparameter selection.
GPT-2 345M is trained on 9B tokens from OpenWebText~\cite{gokaslan2019openwebtext} with the 50,257-token GPT-2 tokenizer.
Llama 1.24B is trained on 25B tokens from a locally saved RefinedWeb corpus~\cite{penedo2023refinedweb} with the 32,000-token JetMoE tokenizer.
Each corpus is consumed through Megatron's indexed \texttt{.bin}/\texttt{.idx} interface with a fixed 99/1/0 train/validation/test split.
The same indexed prefix and deterministic data order are used by every method within a model scale.

The companion code appendix provides the GPT-2 indexing entry point and parameterized launchers for all three scales.
Corpus size and redistribution terms keep raw and indexed data outside the archive.

\noindent\textbf{Recovered data provenance.}
The 100M proxy combines English Wikipedia \texttt{20231101.en} (revision \texttt{b04c8d1ceb2f}) and OpenWebText (revision \texttt{f3808c30e817}); SHA-256 prefix \texttt{f48f6a4d7ba3} identifies its exported Llama-3.1 \texttt{tokenizer.json}.
The Llama corpus uses all 5,534 RefinedWeb shards at revision \texttt{c735840575b6} and the JetMoE tokenizer at revision \texttt{d8fd02ccf791}.
Both pipelines preserve document boundaries and append one EOD token per document; the code manifest records complete shard lists, tokenizer and index hashes, and preprocessing commands.

\subsection{Runs, Randomness, and Evaluation}

All headline long-horizon quality configurations use seed 1234.
Each quality number and trajectory is obtained from one completed matched training trajectory per method and model scale; resumed job segments form part of that single trajectory.
The 100M component-robustness study uses seeds 1234, 4321, and 2718 under
identical hyperparameters and reports descriptive means and sample standard
deviations over the three paired runs.
The 100M proxy and GPT-2 are evaluated every 100 optimizer steps, Llama 1.24B every 1,000 steps, and every validation point averages 10 evaluation iterations through the common BF16 validation path.

The final-5\% mean loss is the arithmetic mean of the validation observations whose training positions lie in the final 5\% of the matched trajectory.
For a method with loss $L_{\rm method}$, gap recovery is
\begin{equation}
 100
 \frac{L_{\rm TE}-L_{\rm method}}
 {L_{\rm TE}-L_{\rm BF16}}\ \% ,
 \label{eq:supp-gap-recovery}
\end{equation}
using the corresponding final-window means.
Final loss is the loss at the last validation point.
The downstream results in Table~\ref{tab:supp-downstream} use the same zero-shot task configuration for every final checkpoint; accuracy is reported per task, and Avg. is the unweighted mean over the 12 accuracy tasks.

\noindent\textbf{Downstream evaluation manifest.}
Table~\ref{tab:supp-downstream} uses lm-evaluation-harness 0.4.13.dev0 at commit \texttt{97a5e2c7}.
It locks the YAML configurations and prompts for the 12 accuracy tasks listed in Table~\ref{tab:supp-downstream}.
Every checkpoint uses zero-shot evaluation over the complete task datasets, BF16 inference, batch size 16, and random/NumPy/PyTorch/few-shot seeds 0/1234/1234/1234.
The 32K tokenizer uses BOS, EOS left-padding, and a 2,048-token limit; the base completion format omits appended EOS and chat templates.
WikiText-2/C4 use local rolling log likelihood; the code manifest records the full commit and tokenizer hashes.

\subsection{Software, Hardware, and Code Map}

The reported implementation uses Python 3.12.12, PyTorch 2.8.0 with CUDA 12.8, Transformer Engine 2.12.0.dev0, and NCCL 2.27.3.
Complete-step timing uses eight NVIDIA RTX PRO 6000 Blackwell GPUs.
The code appendix contains modified Megatron-LM and Transformer Engine trees, patches against recorded upstream bases, launchers, environment metadata, and checksums.
Within that archive, \sar{} maps to the \texttt{fp4\_outlier} selection and sparse-correction path, \awr{} maps to \texttt{weight\_rounding.py}, and complete ResRound is exposed by the joint input-and-weight variants.

\noindent\textbf{Hardware manifest.}
Quality trajectories use four RTX PRO 6000 Blackwell GPUs (DP=4); complete-step timing uses eight (TP=2, DP=4), and maximum-batch timing uses four (TP=2, DP=2).
Saved-input diagnostics use Llama 3 8B captures, while complete-step timing uses Llama 3.1 8B.

\noindent\textbf{GPT-2 SAR configuration audit.}
The reported GPT-2 result uses $\rho_{\rm ref}=0.3\%$.
The 0.1\% setting retained in the companion archive belongs to a separate exploratory run; the GPT-2 production launcher used for the reported result therefore defaults to \texttt{FP4\_OUTLIER\_RATIO=0.003}.

\subsection{AWR Configuration Used by the Main Paper}

Table~\ref{tab:supp-awr-config} collects the production \awr{} settings.

\begin{table}[!htbp]
\centering
\footnotesize
\setlength{\tabcolsep}{3.0pt}
\begin{tabular}{@{}ll@{}}
\toprule
Setting & Value \\
\midrule
Activation sample & 1,024 strided rows \\
Channel-group size & 128 \\
Gram off-diagonal factor & 0.5 \\
Proposals per group & At most 2 \\
Code-change cap & 1.5625\% \\
Guard computation & FP32; TF32 disabled \\
Guard multiplier & $64\epsilon_{\rm fp32}$ \\
Acceptance & Eq.~\ref{eq:supp-exact-guard}; $\epsilon_{\rm guard}=7.6294\times10^{-6}$ \\
\awr{} modules & QKV, attention projection, and FC1 \\
Native RTN & FC2 \\
\bottomrule
\end{tabular}
\caption{\awr{} configuration used by the main-paper method description. The temporary weight retains the native NVFP4 scales and packed layout.}
\label{tab:supp-awr-config}
\end{table}

For each master-weight version, \awr{} samples the first available dense-path
activation, applies adjacent-code proposals and the row guard, and reuses the
packed temporary weight across forward microbatches. The optimizer update
discards this payload and leaves master weights, optimizer state, and
DGRAD/WGRAD representations unchanged.
\FloatBarrier

\section{Additional Quality Results}

\subsection{Llama 1.24B Downstream Results}

Table~\ref{tab:supp-downstream} reports the completed final-checkpoint evaluations. Individual tasks and their macro average provide task-level capability evidence alongside validation loss.

\begin{table}[!htbp]
\centering
\small
\setlength{\tabcolsep}{1.8pt}
\begin{tabular}{l*{15}{r}}
\toprule
Method & ARC-E & ARC-C & Hella. & PIQA & SciQ & Wino. & SWAG & LAMB. & BLiMP & BoolQ & OBQA & MMLU & Avg. & Wiki & C4 \\
       & acc$_n\uparrow$ & acc$_n\uparrow$ & acc$_n\uparrow$ & acc$_n\uparrow$ & acc$_n\uparrow$ & acc$\uparrow$ & acc$_n\uparrow$ & acc$\uparrow$ & acc$\uparrow$ & acc$\uparrow$ & acc$_n\uparrow$ & acc$\uparrow$ & $\uparrow$ & PPL$\downarrow$ & PPL$\downarrow$ \\
\midrule
BF16 & 45.58 & 25.26 & 46.99 & 70.95 & 76.00 & 52.41 & 63.09 & 45.35 & 80.83 & 59.82 & 31.80 & 24.89 & 51.91 & 22.56 & 43.88 \\
\te{} & 44.40 & 25.26 & 45.82 & 70.51 & 74.80 & 52.64 & 62.94 & 44.32 & 80.60 & 54.22 & 30.40 & 23.13 & 50.75 & 23.38 & 44.39 \\
TetraJet-v2 & 45.03 & 26.02 & 46.02 & 70.35 & \textbf{75.20} & 52.33 & 62.59 & 45.88 & \textbf{82.13} & 56.88 & 29.80 & 23.78 & 51.33 & 23.16 & 44.10 \\
Quartet-II & 44.61 & 25.85 & 46.14 & 70.57 & 74.50 & 49.96 & 62.51 & 43.80 & 81.20 & \textbf{60.00} & 31.40 & \textbf{24.71} & 51.27 & 23.08 & 44.14 \\
\midrule
\sar{} & 45.29 & 25.26 & 46.25 & 69.91 & \textbf{75.20} & 50.67 & 63.09 & 45.55 & 81.46 & 59.63 & \textbf{32.20} & 24.08 & \textbf{51.55} & \textbf{22.87} & 44.29 \\
\awronly{} & 45.08 & 25.34 & 45.87 & \textbf{70.67} & 74.20 & \textbf{52.80} & 62.94 & \textbf{46.56} & 80.55 & 54.83 & 31.40 & 23.74 & 51.16 & 23.15 & 44.75 \\
ResRound & \textbf{45.45} & \textbf{26.11} & \textbf{46.52} & 70.57 & 75.00 & 52.25 & \textbf{63.33} & 45.18 & 81.14 & 56.97 & 31.80 & 23.56 & 51.49 & 23.03 & \textbf{43.80} \\
\bottomrule
\end{tabular}
\caption{Llama 1.24B final-checkpoint results after 25B tokens. Accuracies are percentages; acc$_n$ is length-normalized, Avg. averages 12 tasks, and Wiki/C4 report word perplexity. Bold marks the best FP4 result.}
\label{tab:supp-downstream}
\end{table}

\subsection{Three-Seed Robustness on the 100M Proxy}

Table~\ref{tab:supp-component-three-seed} repeats the matched 100M component
comparison with seeds 1234, 4321, and 2718 under fixed hyperparameters and
reports final-5\% mean validation loss for each seed.

\begin{table}[!htbp]
\centering
\scriptsize
\setlength{\tabcolsep}{1.3pt}
\renewcommand{\arraystretch}{1.08}
\begin{tabular}{@{}lrrrr@{}}
\toprule
Method & 1234 & 4321 & 2718 & Mean $\pm$ SD \\
\midrule
BF16 & 3.48823 & 3.49609 & 3.48979 & $3.49137{\pm}0.00416$ \\
\te{} & 3.52201 & 3.52891 & 3.54241 & $3.53111{\pm}0.01037$ \\
\sar{} & 3.51219 & 3.52147 & 3.51672 & $3.51679{\pm}0.00464$ \\
\awronly{} & 3.51923 & 3.52709 & 3.51872 & $3.52168{\pm}0.00469$ \\
ResRound & 3.50972 & 3.51881 & 3.51586 & $3.51480{\pm}0.00463$ \\
\bottomrule
\end{tabular}
\caption{Matched 100M robustness across seeds 1234, 4321, and 2718 under
identical hyperparameters. Entries average validation points from steps
5,700--6,000; the final
column reports the across-seed mean and sample standard deviation. Lower is
better. All \sar{} and ResRound rows use $\rho_{\rm ref}=0.1\%$ throughout.}
\label{tab:supp-component-three-seed}
\end{table}

Across the three paired seeds, \sar{}, \awronly{}, and ResRound reduce
final-window loss relative to \te{} by $0.01432{\pm}0.00992$,
$0.00943{\pm}0.01236$, and $0.01631{\pm}0.00893$, respectively. Their aggregate
\te{}--BF16 gap recoveries are 36.0\%, 23.7\%, and 41.0\%, and all three
variants improve over \te{} in every seed. ResRound attains lower loss than
both component-only variants in every seed, with paired reductions of
$0.00200{\pm}0.00099$ versus \sar{} and $0.00688{\pm}0.00354$ versus
\awronly{}. The per-seed rows directly characterize the complementary
component gains. These results support robustness under the fixed 100M
setting. The main paper's convergence scope remains GPT-2 345M and Llama
1.24B.

\subsection{SAR Residual-Budget Sensitivity}

\begin{figure}[!htbp]
\centering
\begin{minipage}[t]{0.48\textwidth}
  \centering
  \includegraphics[width=\linewidth]{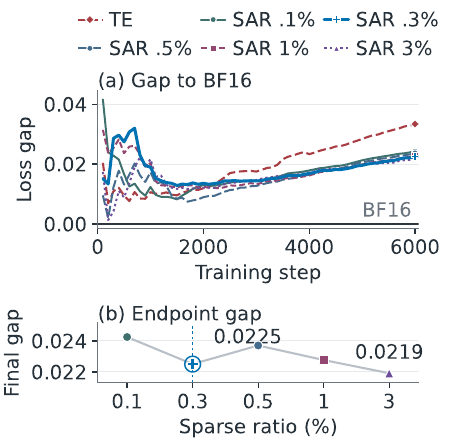}
  \captionof{figure}{100M, 6,000-step residual-budget study. The upper panel shows the BF16 validation-loss gap and the lower panel magnifies endpoints. Curves denote normal-reference probabilities (0.1/0.3\%) or adaptive Top-$k$ densities (0.5/1/3\%).}
  \label{fig:supp-ratio}
\end{minipage}\hfill
\begin{minipage}[t]{0.48\textwidth}
  \centering
  \includegraphics[width=\linewidth]{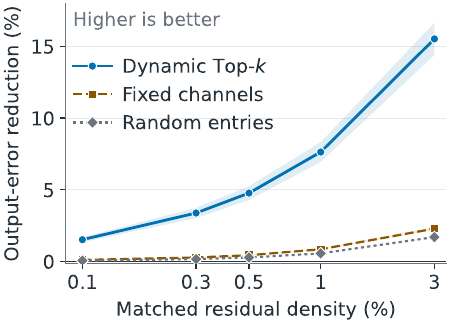}
  \captionof{figure}{Matched-density selector sweep. Top-$k$ and random selection match the fixed-channel count; frozen channels use a disjoint calibration capture. Curves show mean output relative-$L_2$ error reduction with standard-error shading over 96 inputs.}
  \label{fig:supp-selector-ablation}
\end{minipage}
\end{figure}

Figure~\ref{fig:supp-ratio} reports complete residual-budget trajectories for
the 100M-parameter, 6,000-step proxy. The normal-reference threshold with
$\rho_{\rm ref}=0.1\%$ and $0.3\%$ recovers 27.3\% and 32.6\% of the
late-window \te{}--BF16 gap, respectively. The 0.5/1/3\% curves come from an
earlier adaptive Top-$k$ sweep and extend the operating-range evidence; the
$0.1/0.3\%$ threshold curves supply the within-selector comparison. The mildly
non-monotonic sweep supports $0.3\%$ as an empirically selected working point
whose optimum may vary with scale.

\subsection{Matched-Density Selector Comparison}

We compare selectors on 96 saved Llama 3 8B FPROP inputs from QKV, Proj, FC1, and FC2 across eight layers and three training stages.
Fixed channels are ranked by their $L_2$ energy on a disjoint calibration capture and then frozen; random selection samples individual elements without replacement.
At target densities of 0.1, 0.3, 0.5, 1, and 3\%, exact dynamic Top-$k$ and random selection match the fixed-channel element count on every input; realized means are 0.098, 0.296, 0.492, 0.996, and 2.996\%.
Here exact dynamic Top-$k$ ranks individual entries by $|A_{ij}|$; it is distinct from the mean-centered-magnitude threshold used by the runtime selector.

Current-input selection yields 1.52--15.52\% mean error reduction, versus
0.11--2.29\% for fixed channels and 0.06--1.70\% for random entries, and wins
479 of 480 input--density comparisons. At the 0.3\% working point, the runtime
normal-reference threshold stays within 0.03 error-reduction points of exact
Top-$k$ at the module level.

\begin{table}[!htbp]
\centering
\footnotesize
\setlength{\tabcolsep}{1.8pt}
\begin{tabular}{lrrrrrr}
\toprule
Module & Kurt. & $G_{0.3}$ & $G_{3}$ & $\Delta G/\Delta\rho$ & $\rho_{\rm norm}$ & $G_{\rm norm}$ \\
\midrule
QKV  & $-0.17$ & 1.23 & 8.91  & 2.84 & 0.22\% & 0.98 \\
FC1  & $-0.21$ & 1.19 & 8.72  & 2.79 & 0.20\% & 0.89 \\
Proj & 0.98    & 1.77 & 10.19 & 3.12 & 0.35\% & 2.15 \\
FC2  & 18.97   & 9.32 & 34.27 & 9.24 & 2.47\% & 31.09 \\
\bottomrule
\end{tabular}
\caption{Tail-adaptive allocation over 24 inputs per module. ``Kurt.'' is excess
kurtosis; $G_{0.3}$/$G_3$ are Top-$k$ error reductions at 0.3/3\% density;
$\Delta G/\Delta\rho$ is their marginal gain. $\rho_{\rm norm}$/$G_{\rm norm}$
come from the normal-reference threshold at $\rho_{\rm ref}=0.3\%$.}
\label{tab:supp-tail-adaptive-budget}
\end{table}

At 0.3\% density, FC2 gives the largest error reduction (9.32\% versus 1.77\%
for Proj). From 0.3\% to 3\%, its marginal gain is 9.24 points per density
point, 2.96$\times$ the strongest alternative. The normal-reference threshold
assigns FC2 2.47\% density and obtains 31.09\% error reduction, supporting
preferential FC2 allocation while leaving exact-density optimization open.

\subsection{Held-Out Reconstruction Evaluation for AWR}

The full-row guard in the main paper guarantees non-increasing reconstruction
error on the activation sample $X_s$ used to construct the temporary weight.
We evaluate transfer to unseen activations using the temporary \awr{} weight
for the layer-0 QKV projection of a Llama 1.24B
checkpoint using exact forward activations from disjoint RefinedWeb intervals.
Each of eight trials reserves 8,192 held-out evaluation tokens.

The production \awr{} configuration (1,024 proposal tokens, at most two
changes per 128-channel group, and proposal-only selection) reduces held-out layer-output
reconstruction error by 11.008\% relative to the native RTN NVFP4 weight while
changing 1.530\% of weight codes. An independent 1,024-token audit yields an
11.096\% reduction (0.545-point sample standard deviation) and lowers
regressed output rows from 4.362\% to 2.738\%. The audit variants provide diagnostic transfer evidence; the
headline training runs use the production proposal-only configuration.

\begin{table}[!htbp]
\centering
\scriptsize
\setlength{\tabcolsep}{2.4pt}
\caption{Held-out reconstruction for Llama 1.24B layer-0 QKV over eight trials
of 8,192 disjoint tokens. $\Delta E<0$ denotes lower error than native RTN
NVFP4; regressed rows have higher held-out error.}
\label{tab:awr-heldout}
\begin{tabular}{lrrr}
\toprule
Proposal/audit & $\Delta E$ (\%) & Regr. rows (\%) & Changed codes (\%) \\
\midrule
1024 / 0    & $-11.008$ & 4.362 & 1.530 \\
1024 / 512  & $-10.886$ & \textbf{2.643} & 1.449 \\
1024 / 1024 & $\mathbf{-11.096}$ & 2.738 & 1.469 \\
\bottomrule
\end{tabular}
\end{table}

\section{SAR Error Decomposition and Threshold Interpretation}

\subsection{Forward-Error Decomposition}

We make explicit how the sparse residual changes the forward quantization error.
For clarity, we omit the bias and define
\[
 E_A=Q(A_d)-A_d,\qquad
 E_W=Q(W^\top)-W^\top.
\]
Using $A=A_d+A_s$, the difference between the \sar{} output and the BF16 reference is
\begin{align}
 \widehat Y_{\rm SAR}-Y
 &=Q(A_d)Q(W^\top)+A_sW^\top-AW^\top \nonumber\\
 &=E_AW^\top+Q(A_d)E_W .
 \label{eq:supp-sar-decomp}
\end{align}
Consequently,
\begin{equation}
 \lVert\widehat Y_{\rm SAR}-Y\rVert_F
 \leq
 \lVert E_A\rVert_F\lVert W^\top\rVert_2
 +
 \lVert Q(A_d)\rVert_2\lVert E_W\rVert_F .
 \label{eq:supp-sar-bound}
\end{equation}
The selected values in $A_s$ contribute through the BF16 master weight, removing their direct activation-quantization term from Eq.~\ref{eq:supp-sar-decomp}.
Selection also changes $E_A$ indirectly because the selected values are removed before the native block scales for $A_d$ are computed.
For comparison, dense native quantization has the analogous decomposition
\[
 Q(A)Q(W^\top)-AW^\top
 =[Q(A)-A]W^\top+Q(A)E_W.
\]
Thus, \sar{} targets the activation-error term while retaining the native dense product.
This decomposition explains the error mechanism. A monotonic-improvement guarantee would additionally require control of the changed factor multiplying $E_W$.

With \awr{}, define $E_{\widetilde W}=\widetilde W^\top-W^\top$.
The same calculation gives
\[
 \widehat Y_{\rm ResRound}-Y
 =E_AW^\top+Q(A_d)E_{\widetilde W}.
\]
The \awr{} reconstruction objective directly reduces the sampled Frobenius norm of the second term, whereas \sar{} primarily reduces the first.
This separation explains the complementarity of the two mechanisms. The full-row guard guarantees improvement on the sampled activation used to construct $\widetilde W$.

\subsection{Normal-Reference Threshold}

Let $Z=(A_{ij}-\mu_A)/\sigma_A$ and
$z_{\rm ref}=\Phi^{-1}(1-\rho_{\rm ref}/2)$.
The realized residual density can be written as the empirical tail probability
\begin{equation}
 \rho(A)
 =\frac{1}{mk}\sum_{i,j}
 \mathbf{1}\!\left[|Z_{ij}|\geq z_{\rm ref}\right].
 \label{eq:supp-realized-density}
\end{equation}
For standardized normal activations, the corresponding population density equals $\rho_{\rm ref}$.
For arbitrary standardized activation distributions, Eq.~\ref{eq:supp-realized-density} evaluates the empirical mass beyond the same reference threshold.
Current tail shape therefore determines the realized density, with $\rho_{\rm ref}$ supplying the reference probability.

\subsection{Sparse-Correction Work Model}

Let $q=\operatorname{nnz}(A_s)$ and let the output width be $n$.
Let $\mathcal I=\{(i,k):A_{s,ik}\neq0\}$, and let $\mathbf e_i$ be the $i$th standard basis vector in the output-row dimension.
The exact residual product can be written as
\begin{equation}
 A_sW^\top
 =
 \sum_{(i,k)\in\mathcal I}
 A_{s,ik}\mathbf e_i W_{:,k}^{\top}.
\end{equation}
Its arithmetic work is therefore $O(qn)$.
If every selected contribution streams its length-$n$ BF16 weight operand once, the corresponding logical weight-operand volume is
\begin{equation}
 B_{\rm logical}=2qn
 =2\rho mkn\ \text{bytes},
 \label{eq:supp-sparse-logical-bytes}
\end{equation}
where $\rho=q/(mk)$ is the realized density.
Equation~\ref{eq:supp-sparse-logical-bytes} provides a work and operand-volume proxy; actual DRAM traffic also reflects shared weight rows and cache reuse.
Additional costs include record reads, output accumulation, launch overhead, and irregular-access effects.
Nevertheless, its linear dependence on both realized density and output width explains why an exact correction that is inexpensive at low density can become exposed for heavy-tailed contraction inputs.
The implementation consequently bounds the residual work admitted to the in-GEMM path and sends the complete remainder to the overflow kernel; Table~\ref{tab:supp-fc2-density-timing} measures this boundary for FC2.

\section{AWR Guard Guarantee}

Let $E=Q(W)-W$ and let $D$ have the same shape as $E$, with accepted row updates in their corresponding rows and zeros in rejected rows.
For output row $i$, define
\[
 b_i=\lVert X_se_i\rVert_2^2,\qquad
 u_i=\lVert X_s(e_i+d_i)\rVert_2^2 .
\]
The main paper states the scale-relative margin as
\begin{equation}
 u_i < (1-\epsilon)b_i,\qquad 0\leq\epsilon<1.
 \label{eq:supp-relative-guard}
\end{equation}
The implementation uses
\begin{equation}
\begin{aligned}
 u_i
 &<
 b_i-\epsilon_{\rm guard}\max(b_i,u_i,1),\\
 \epsilon_{\rm guard}
 &=64\epsilon_{\rm fp32}\\
 &=7.62939453125\times10^{-6}.
\end{aligned}
 \label{eq:supp-exact-guard}
\end{equation}
Both energies are evaluated in FP32 with TF32 disabled. For $b_i\geq1$,
Eq.~\ref{eq:supp-exact-guard} reduces to Eq.~\ref{eq:supp-relative-guard} with
$\epsilon=\epsilon_{\rm guard}$; for $b_i<1$, the unit clamp supplies a
deterministic margin above FP32 reduction noise.
Thus,
\begin{equation}
 \lVert X_s(E+D)^\top\rVert_F^2\leq
 \lVert X_sE^\top\rVert_F^2,
\end{equation}
with strict inequality whenever at least one row is accepted.
The objective separates row-wise as
$\sum_i\lVert X_s(e_i+d_i)\rVert_2^2$; summing
Eq.~\ref{eq:supp-exact-guard} over accepted rows proves the claim.

\section{Fused Kernel Implementation Details}

\subsection{Fused Selection, Quantization, and Packing}

The producer follows the same two-pass organization required by native NVFP4 activation preparation.
The statistics pass combines the reductions used for the current activation mean, variance, and quantization scales.
The quantization pass writes the required row-wise and column-wise NVFP4 views and their block scales while applying the mean-centered threshold.
An unselected entry is quantized into $Q(A_d)$; a selected entry is replaced by zero on the dense path and emitted as a sparse BF16 record.
The row-wise scale factors are written directly in the swizzled layout expected by the Blackwell block-scaled GEMM, eliminating a separate scale-layout conversion.
The producer writes only the quantized dense operand and packed sparse records.

Each sparse record packs the input-column index and the raw BF16 value bits into one 32-bit word.
For each activation row, a count records the number of selected entries.
The first $c$ records are stored in a fixed-stride prefix array of shape $[m,c]$; unused prefix slots are ignored according to the row count.
Any additional records are compacted into a tail buffer with row offsets.
The capacities used in the reported component experiments are $c=12$ for Proj, $c=16$ for QKV and FC1, and $c=24$ for FC2.
These shape-specific scheduling parameters bound in-GEMM work; the tail path preserves every additional selection.

\subsection{Tensor-Core Mainloop and CUDA-Core Correction}

The consumer assigns dedicated warp groups to the block-scaled NVFP4 Tensor Core mainloop and to the capacity-bounded BF16 correction.
For a given output tile, the Tensor Core path computes $Q(A_d)W_f^\top$, where $W_f$ is either the native quantized weight or the \awr{} weight.
The CUDA Core path reads the prefix records, decodes their column indices and BF16 values, and accumulates the corresponding products with the BF16 master weight into the same output tile.
Sharing the output tile fuses correction accumulation into the consumer output.
The prefix capacity bounds the sparse work assigned to the in-GEMM path so that it can overlap the dense mainloop.
It also keeps the sparse-side work and resource allocation of the dense kernel independent of the heaviest activation rows.
The bounded prefix keeps irregular master-weight reads and temporary state fixed within the predictable overlap region, while the separate tail path preserves the complete correction.

The tail is processed by a fixed-launch follow-up kernel.
Its work count remains on the device; a zero count yields a kernel no-op while preserving a fixed host path and launch shape.
Preallocated prefix and tail buffers likewise keep replay shapes fixed.
These choices allow the runtime selector and correction path to remain compatible with CUDA Graph replay even though the selected entries change from one activation to the next.

\subsection{Overflow Correctness}

Two capacities serve different purposes.
The per-row prefix capacity selects the execution path: the fused GEMM handles prefix entries, and the tail kernel corrects every remaining entry.
Separately, the preallocated tail buffer has a producer-safe total capacity.
If the observed count exceeds that allocation, the implementation enlarges the capacity policy, repacks the complete selected set, and recomputes the affected dense-plus-prefix output before applying the tail correction.
Exact repacking preserves the complete selected set whenever the allocation grows.

\subsection{Tensor-Parallel All-Gather Optimization}

For a column-parallel linear layer under sequence parallelism, the throughput implementation applies selection and NVFP4 preparation to each producer-local activation shard before tensor-parallel all-gather (AG).
A two-element MAX all-reduce first obtains TP-global row-wise and column-wise amax values, after which each rank requantizes its local dense component using the aligned values.
This producer-local path communicates quantized consumer-ready operands directly.
Here the activation $A$ in the selector is the producer-local linear input under sequence parallelism; the all-reduce aligns the native dense-path quantization scales, while residual selection remains producer-local.

The AG adapter coalesces NVFP4 data/scales, sparse records, counts, offsets, and
overflow metadata into fixed-shape rank-major buffers consumed directly by the
fused kernel. Complete-step timing includes this communication path and its
metadata; the \awronly{} variant uses the same quantize-before-AG and
consumer-ready layout with zero residual density.

\noindent\textbf{Communicated payload.}
The communication volume can be determined exactly from the fixed runtime buffers.
Let $S=\lceil M\rceil_{128}\lceil\lceil K/16\rceil\rceil_{4}$ be the number of bytes in one padded NVFP4 scale layout, $c$ the prefix capacity, and $C_{\rm tail}$ the tail-record capacity.
Native TE-NVFP4 communicates $B_{\rm TE}=MK/2+S$ bytes per producer rank for a row-wise operand, whereas the optimized \sar{} path communicates
\begin{equation}
 B_{\rm AG}
 =MK/2+2S+4Mc+4C_{\rm tail}+8M+O(1).
 \label{eq:supp-ag-bytes}
\end{equation}
The additional terms are the second, consumer-swizzled scale layout, packed prefix and tail records, row offsets, and overflow metadata.
Table~\ref{tab:supp-ag-payload} instantiates Eq.~\ref{eq:supp-ag-bytes} for the two tuned TP=2 QKV/FC1 producer shapes, where $c=16$ and $C_{\rm tail}=M$.

\begin{table}[t]
\centering
\footnotesize
\setlength{\tabcolsep}{2.6pt}
\begin{tabular}{lrrrrr}
\toprule
Local $(M,K)$ & BF16 & TE & \sar{} & vs. BF16 & vs. TE \\
\midrule
$(4096,4096)$ & 32.00 & 9.00  & 10.30 & $-67.8\%$ & $+14.4\%$ \\
$(8192,4096)$ & 64.00 & 18.00 & 20.59 & $-67.8\%$ & $+14.4\%$ \\
\bottomrule
\end{tabular}
\caption{Analytical per-rank AG payload in MiB ($2^{20}$ bytes). \sar{} includes
all consumer-ready tensors; NCCL protocol overhead and the two-element amax
all-reduce are additional.}
\label{tab:supp-ag-payload}
\end{table}

\noindent\textbf{AG-latency ablation.}
On saved QKV and FC1 inputs, 10 warmups and 30 Blackwell TP=2 measurements
reduce worst-rank median AG latency from 1.4118 to 0.7524 ms (1.88$\times$)
and from 1.3975 to 0.7364 ms (1.90$\times$), respectively. Gathered buffers
match the reconstruction reference bitwise. The ablation's 256-record tail
allocation covers its saved inputs; Table~\ref{tab:supp-ag-payload} uses the
production budget $C_{\rm tail}=M$.

\FloatBarrier
\section{Efficiency Evaluation and Timing Details}

\subsection{AWR-Only Timing Attribution}

The \awronly{} row is 3.6\% faster than stock \te{} on 7B and 8B because it
combines \awr{} with the custom quantize-before-AG and consumer-ready layout.
The matched fused control below isolates \awr{}'s incremental cost.

Table~\ref{tab:supp-awr-fair-timing} reports a counterbalanced experiment. The control
uses the same quantizer, communication path, and quantized GEMM as
\awronly{}, with activation residuals and \awr{} turned off.

\noindent\begin{minipage}{\columnwidth}
\centering
\scriptsize
\captionsetup{hypcap=false}
\setlength{\tabcolsep}{2.5pt}
\renewcommand{\arraystretch}{1.08}
\begin{tabular}{@{}lrrr@{}}
\toprule
Method & Step time (ms) &
vs. \te{} (\%) & vs. control (\%) \\
\midrule
\multicolumn{4}{@{}l}{\emph{Llama 2 7B}} \\
\te{} & $5587.68{\pm}1.56$ & -- & -- \\
Fused control & $5197.13{\pm}2.50$ & $+7.515{\pm}0.028$ & -- \\
\awronly{} & $5397.40{\pm}1.97$ & $+3.525{\pm}0.056$ & $-3.710{\pm}0.077$ \\
\addlinespace
\multicolumn{4}{@{}l}{\emph{Llama 3.1 8B}} \\
\te{} & $4304.92{\pm}2.96$ & -- & -- \\
Fused control & $4027.97{\pm}2.73$ & $+6.876{\pm}0.125$ & -- \\
\awronly{} & $4172.92{\pm}1.79$ & $+3.163{\pm}0.047$ & $-3.474{\pm}0.069$ \\
\bottomrule
\end{tabular}
\captionof{table}{Counterbalanced \awronly{} timing over three restarts (median of 40
post-warmup steps per restart). Paired throughput differences isolate \awr{} cost.}
\label{tab:supp-awr-fair-timing}
\end{minipage}

The fused control gains 7.515\%/6.876\% over stock \te{} on 7B/8B; after
\awr{} costs 3.710\%/3.474\%, the net gains remain 3.525\%/3.163\%.

\subsection{AWR Construction Cost}

Table~\ref{tab:supp-awr-construction} separates preparation,
selection/guard/packing, cache-miss construction, and payload reuse for the
three \awr{} module types, quantifying $T_{\rm AWR}/R$.

\noindent\begin{minipage}{\columnwidth}
\centering
\scriptsize
\captionsetup{hypcap=false}
\setlength{\tabcolsep}{2.4pt}
\renewcommand{\arraystretch}{1.08}
\begin{tabular}{@{}lrrrrr@{}}
\toprule
Module & $N{\times}K$ & $X$ deq. & $W$ deq. & Static & Select/guard/pack
\\
\midrule
QKV  & $3072{\times}1024$ & 0.090 & 0.045 & 0.113 & 1.164 \\
Proj & $1024{\times}1024$ & 0.086 & 0.043 & 0.110 & 0.877 \\
FC1  & $5632{\times}1024$ & 0.221 & 0.101 & 0.289 & 1.372 \\
\bottomrule
\end{tabular}

\vspace{3pt}
\begin{tabular}{@{}lrrr@{}}
\toprule
Module & Cold & Hit & Amortized/call \\
\midrule
QKV  & 1.468 & 0.039 & 0.754 \\
Proj & 1.064 & 0.038 & 0.551 \\
FC1  & 1.372 & 0.040 & 0.706 \\
\bottomrule
\end{tabular}
\captionof{table}{AWR construction on $8192{\times}1024$ 100M layer-0 inputs:
synchronized median ms over 30 measurements after five warmups. ``Cold'' is a
cache miss, ``Hit'' is reuse, and ``Amortized/call'' averages both for $R=2$.}
\label{tab:supp-awr-construction}
\end{minipage}

At $R=2$, amortized construction costs 0.551--0.754 ms per call; the matched
control above includes this cost in the reported net gain.

\subsection{Complete-Step Timing Protocol}

Complete-step timing covers Llama 2 7B (6.74B parameters), Llama 3.1 8B
(8.03B), Llama 2 13B (13.02B), and Qwen2.5 14B (14.77B) on eight NVIDIA RTX
PRO 6000 Blackwell GPUs. All configurations use sequence length 4,096, tensor
parallelism 2, data parallelism 4, and a single pipeline stage. The 7B/8B
models use micro/global batch sizes 6/48 and 4/32; 13B/14B use 1/8. Methods
share launchers and runtime configuration. We report medians and 10th--90th
percentiles over 40 steps after 20 warmups, including the complete forward,
backward, optimizer, communication, and amortized \awr{} path.

\begin{table}[!htbp]
\centering
\scriptsize
\setlength{\tabcolsep}{2.2pt}
\renewcommand{\arraystretch}{1.08}
\begin{tabular*}{\textwidth}{@{\extracolsep{\fill}}lrrrrr@{}}
\toprule
Model & BF16 & \te{} & \sar{} & \awronly{} & ResRound \\
\midrule
\multicolumn{6}{l}{\emph{Step time: median [10th, 90th percentile] (ms)}} \\
Llama 2 7B
& 7347.3 [7341.3, 7355.1]
& 5332.8 [5327.7, 5336.7]
& 5333.5 [5329.7, 5340.0]
& 5143.0 [5139.1, 5146.1]
& 5520.3 [5513.9, 5525.0] \\
Llama 3.1 8B
& 5539.0 [5535.7, 5543.8]
& 4106.5 [4102.7, 4113.0]
& 4102.9 [4097.8, 4133.0]
& 3959.3 [3955.8, 3965.5]
& 4265.0 [4259.4, 4268.7] \\
Llama 2 13B
& 3068.3 [3065.1, 3076.4]
& 2559.9 [2554.5, 2573.3]
& 2643.3 [2635.9, 2884.3]
& 2739.8 [2733.1, 2797.5]
& 2973.9 [2964.2, 3286.5] \\
Qwen2.5 14B
& 3669.9 [3662.2, 3683.3]
& 3040.5 [3030.1, 3068.0]
& 3115.1 [3106.9, 3394.8]
& 3149.7 [3126.4, 3210.2]
& 3357.9 [3344.8, 3609.1] \\
\addlinespace
\multicolumn{6}{l}{\emph{Median training throughput (ktok/s)}} \\
Llama 2 7B   & 26.759 & 36.868 & 36.863 & 38.228 & 35.615 \\
Llama 3.1 8B & 23.664 & 31.918 & 31.947 & 33.105 & 30.732 \\
Llama 2 13B  & 10.680 & 12.801 & 12.397 & 11.960 & 11.019 \\
Qwen2.5 14B  &  8.929 & 10.777 & 10.519 & 10.404 &  9.758 \\
\bottomrule
\end{tabular*}
\caption{Absolute eight-GPU complete-step measurements underlying the main-paper
timing results. Throughput is fixed tokens per step divided by median step time.}
\label{tab:supp-absolute-timing}
\end{table}
\FloatBarrier

ResRound retains 96.6\%/96.3\% of \te{} throughput on 7B/8B and
86.1\%/90.5\% on resource-constrained 13B/14B. The corresponding BF16
speedups are 1.33$\times$/1.30$\times$ and 3.1\%/8.5\%; \sar{} and \te{}
differ by below 0.1\% on 7B/8B.

\noindent\begin{minipage}{\columnwidth}
\centering
\footnotesize
\captionsetup{hypcap=false}
\setlength{\tabcolsep}{3.5pt}
\renewcommand{\arraystretch}{1.08}
\begin{tabular}{@{}lrrr@{}}
\toprule
Metric & \te{} & ResRound & Retained \\
\midrule
\multicolumn{4}{@{}l}{\emph{GPT-2 345M: seq. 1,024; MBS/GBS 134/536}} \\
Step time (ms) & 3,583.6 & 3,755.7 & -- \\
Throughput (ktok/s) & 153.160 & 146.144 & 95.4\% \\
\addlinespace
\multicolumn{4}{@{}l}{\emph{Llama 1.24B: seq. 2,048; MBS/GBS 49/196}} \\
Step time (ms) & 4,814.0 & 5,335.6 & -- \\
Throughput (ktok/s) & 83.383 & 75.232 & 90.2\% \\
\bottomrule
\end{tabular}
\captionof{table}{Largest-common-microbatch four-GPU throughput (TP=2, DP=2,
sequence parallelism, two accumulation steps): 60 post-warmup medians with
zero skipped/NaN iterations. ``Retained'' is relative to \te{}.}
\label{tab:supp-max-batch-timing}
\end{minipage}

\subsection{Component Timing Protocol}

We isolate dense--sparse overlap at controlled 0.3\% global Top-$k$ density;
runtime training uses the mean-centered threshold. Per-row capacities are 12
for Proj, 16 for QKV/FC1, and 24 for FC2. Table~\ref{tab:supp-fusion} compares
dense NVFP4 GEMM, serial sparse correction, and the complete overlapped path.

\begin{table}[!htbp]
\centering
\scriptsize
\setlength{\tabcolsep}{1.8pt}
\begin{tabular}{lrrrrrrrrr}
\toprule
Component & $M$ & $N$ & $K$ & Dense & Serial & Overlap & Speedup & Hidden & Coverage \\
\midrule
Proj & 16384 & 4096 & 2048 & 0.2126 & 0.3559 & 0.2621 & 1.36$\times$ & 65.4\% & 99.4\% \\
QKV & 8192 & 3072 & 4096 & 0.1688 & 0.2672 & 0.2130 & 1.25$\times$ & 55.1\% & 97.8\% \\
FC1 & 8192 & 14336 & 4096 & 0.6918 & 1.1378 & 0.8909 & 1.28$\times$ & 55.4\% & 97.7\% \\
FC2 & 16384 & 4096 & 7168 & 0.6616 & 1.0297 & 0.8202 & 1.26$\times$ & 56.9\% & 97.4\% \\
\bottomrule
\end{tabular}

\vspace{3pt}
\begin{tabular}{rrrrrr}
\toprule
Density & Dense & Overlap & Serial & Overlap/Dense & Hidden \\
\midrule
0.3\% & 0.6616 & 0.8202 & 1.0297 & 1.24$\times$ & 56.9\% \\
1.0\% & 0.6519 & 1.6451 & 1.9442 & 2.52$\times$ & 23.1\% \\
3.0\% & 0.6468 & 3.8902 & 4.1765 & 6.01$\times$ & 8.1\% \\
\bottomrule
\end{tabular}
\caption{Component timing in ms. The upper panel uses 0.3\% global Top-$k$; the lower panel gives the FC2 density boundary at prefix capacity 24. ``Serial'' adds an independent correction, while ``Overlap'' includes in-GEMM correction and overflow. Values are paired medians over 50 iterations after 10 warmups.}
\label{tab:supp-fusion}
\label{tab:supp-fc2-density-timing}
\end{table}

\enlargethispage{2\baselineskip}
Overlap accelerates serial correction by 1.25--1.36$\times$, hides
55.1--65.4\% of its increment, and covers 97.4--99.4\% of selections in-GEMM;
the worst relative $L_2$ difference across 22 points is 0.3907\%.
At $\rho_{\rm ref}=0.3\%$, realized densities are 0.35/0.22/0.20/2.47\% for
Proj/QKV/FC1/FC2; complete-step results include selection, packing, and overflow.

\FloatBarrier
\section{Limitations and Scope}

End-to-end quality covers matched GPT-2 345M and Llama 1.24B training; larger
models and longer budgets remain future work. The \awr{} guard covers its
construction sample and master weight, with convergence supported by matched
training. Module density follows activation-tail shape. Component timings
isolate overlap, while complete-step results include selection, communication,
overflow, optimizer work, and \awr{} construction.

\end{document}